\pdfoutput=1
\documentclass[11pt,letterpaper]{article}
\usepackage[margin=0.93in,top=0.86in,bottom=0.88in,footskip=28pt]{geometry}
\usepackage[T1]{fontenc}
\usepackage{mathptmx,amsmath,graphicx,booktabs,caption,microtype,enumitem,xcolor}
\usepackage[hidelinks]{hyperref}
\hypersetup{pdftitle={FoVDet3D: Multi-Camera 3D Object Detection from UAVs without a Fixed 3D Output Region},pdfauthor={Sungjun Shin}}
\newcommand{\lead}[1]{\par\smallskip\noindent\textbf{#1.}\enspace}
\newcommand{\tstyle}{\centering\small\setlength{\tabcolsep}{5pt}\renewcommand{\arraystretch}{1.1}}
\newcommand{\pmval}[2]{\ensuremath{#1\,{\scriptstyle\pm\,#2}}}
\newcommand{\mult}[1]{\ensuremath{\times #1}}
\newcommand{\degval}[1]{\ensuremath{#1^\circ}}
\newcommand{\tabpart}[2]{\renewcommand{\thetable}{#1#2}\renewcommand{\theHtable}{#1#2}}
\newcommand{\tabreset}[1]{\setcounter{table}{#1}\renewcommand{\thetable}{\arabic{table}}\renewcommand{\theHtable}{\arabic{table}}}
\newcommand{\authorblock}{\vspace{9pt}{\large Sungjun Shin}\\[3pt]REALTIMEVISUAL\\[2pt]{\small\texttt{sjshin@realtimevisual.com}}\par}
\begin{document}
\begin{center}
{\LARGE\bfseries FoVDet3D: Multi-Camera 3D Object Detection from UAVs\\[3pt] without a Fixed 3D Output Region\par}
\authorblock
\end{center}

\begin{abstract}
In oblique aerial images, vehicles can remain visible well beyond the boundaries of a detector's 3D output region. We present FoVDet3D, a multi-camera detector for unmanned aerial vehicles (UAVs) that predicts 3D box centers without specifying this region in advance. Each query predicts the image projection of a box center in one camera and its height above a reference plane. Camera calibration, attitude, and height above the plane then determine the location of the center along the viewing ray. We use image coordinates and relative height for matching and regression. A final pass over higher-resolution features adjusts the image point and recomputes depth at the predicted height. On the official UAV3D task, our single-frame model achieves 0.684 validation mAP and 0.678 test mAP. Across the training and validation splits, 55\% of cars meeting our visibility criterion lie outside the official label boundary. We therefore evaluate detection on all visible cars in the validation and test splits. On the visible-car test set, image-plane refinement improves single-frame mAP by 0.012 within 50~m and by 0.155 at 150--200~m. Switching from the official training labels to visible-car labels raises mAP outside the boundary from 0.000 to 0.607. Overall, our single-frame model achieves 0.733 mAP, compared with 0.409 for the official DETR3D implementation at twice its original horizontal range, its best setting on validation.

\end{abstract}

\section{Introduction}
A car near the top of an oblique aerial image may be hundreds of meters from the aircraft. Its projected center falls inside the image, yet its 3D center may lie outside the volume a detector can represent. The ground in view changes with altitude and camera orientation, making it difficult to choose a single output volume for a UAV.

We exploit the fact that a calibrated image point defines a viewing ray. The height of the car's center then specifies its position along the ray. Predicting these two quantities lets the detector locate cars without a preset horizontal range. A small change in the image point rotates the viewing ray. At a fixed height, this also changes the recovered depth, so we can refine distant 3D centers using local image features.

\begin{figure}[!htb]\centering\includegraphics[width=1\linewidth]{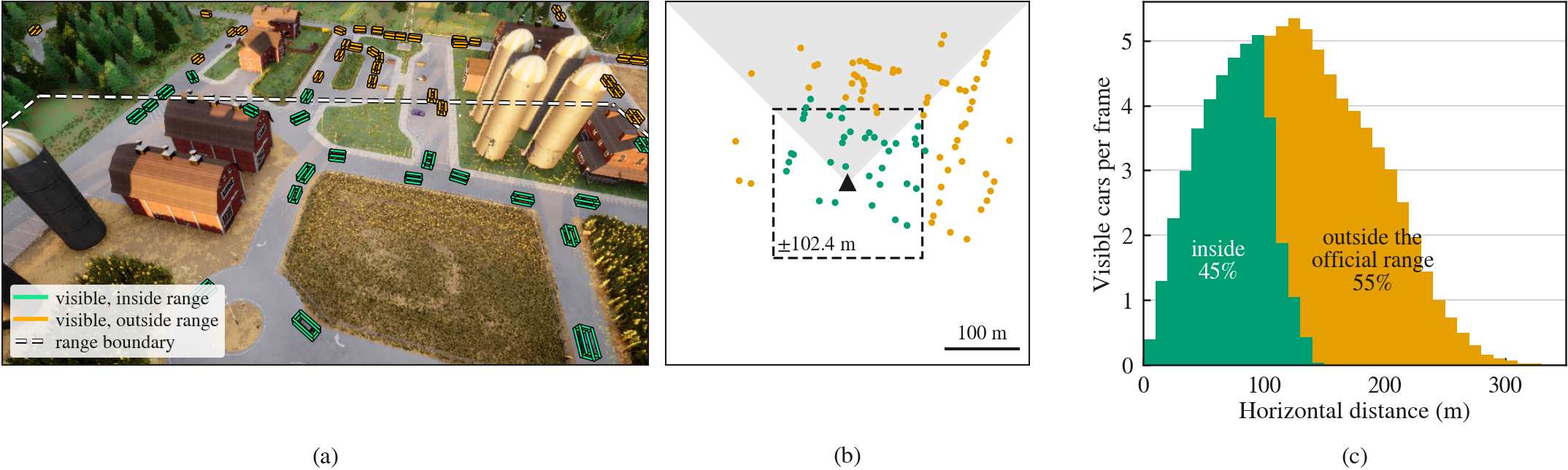}\caption{\textbf{Visible cars and the official UAV3D boundary.} Green and orange denote cars inside and outside the official square, respectively. (a) Front view of a frame selected for its many distant cars. The dashed line marks the boundary. (b) Plan view of cars visible in any of the five cameras. The triangle marks the UAV and the shaded area shows the front camera's field of view. (c) Validation counts in 10~m bins. Between 102.4 and about 145~m, a car can fall on either side of the square depending on its bearing.}\label{fig:1}\end{figure}

Figure~\ref{fig:1} shows how far the visible scene extends beyond the labeled region on UAV3D~\cite{r1}. The official annotations used for training and evaluation cover a square extending 102.4~m in each direction from the point directly below the UAV. Across training and validation, we find an average of 89.9 visible cars per frame, including 49.0 outside the square. Conversely, 16\% of the cars in the official ground truth fail our visibility test. Even when we require vehicle pixels to cover more than 30\% of the projected box region, 51.8\% of the qualifying cars in the validation set still lie outside the square.

The output region, training labels, and evaluation protocol can have different spatial limits. DETR3D~\cite{r2} and PETR~\cite{r3} map sigmoid outputs into a fixed 3D volume. PETR also uses this volume to construct positional embeddings. The training labels determine which cars supply positive examples, while the evaluator decides which predictions to score. On UAV3D, for instance, the evaluator retains predictions within a 150~m radius, including some outside the labeled square. Enlarging the output volume alone leaves the training labels unchanged.

Monocular detectors have used ground geometry to estimate depth in roadside and aerial images~\cite{r4,r5}. We extend this idea to a multi-camera query detector, FoVDet3D (field-of-view 3D detector), and use it to study how the output representation and the extent of supervision affect detection. We make two contributions.
\begin{enumerate}[leftmargin=1.6em,topsep=4pt,itemsep=4pt,parsep=0pt]
\item \textbf{A multi-camera detector without a fixed 3D output region.}
We carry the projected center and its height above a reference plane through the decoder, use them for matching and regression after assigning a view to each predicted and annotated center, and refine the final image point at higher resolution. On the visible-car validation task, this last step raises single-frame mAP from 0.622 to 0.735. The gain is 0.011 within 50~m and 0.158 at 150--200~m.
\item \textbf{An evaluation of detection beyond the label boundary.}
We show that 55\% of visible cars lie outside the official label boundary and construct a visible-car task from the released 3D annotations and segmentation masks. On the official task, doubling the configured range with the labels held fixed reduces validation mAP by 0.057 for DETR3D and 0.027 for PETR. On the visible-car task, we vary the training labels while keeping our architecture and evaluation set fixed. Recall beyond the labeled region remains low even when we exclude unmatched queries there from the background loss.
\end{enumerate}

\section{Related Work}
\lead{Ground geometry in 3D detection}
Detectors use ground geometry at different stages. BEVHeight~\cite{r6} predicts a height for each pixel to lift image features onto a fixed bird's-eye-view (BEV) grid. MonoGAE~\cite{r7}, CHARM3R~\cite{r8}, and CoIn3D~\cite{r9} incorporate ground geometry into decoder inputs, depth estimation, and image features, respectively. They retain either depth regression or the spatial bounds of the underlying detector.

Our approach builds on the classical use of ray intersections with terrain models in UAV geolocation~\cite{r10}. MOSE~\cite{r4} predicts the image projection of the bottom center of a 3D box and the height of that point above a virtual ground plane. It aggregates scene cues across frames from a fixed roadside camera. On a moving UAV, the same pixel typically corresponds to a different ground location in the next frame.

MonoFHD~\cite{r5} combines flight altitude with object and camera geometry to estimate depth from a single UAV image, then predicts a depth correction. DHD~\cite{r11} and UCDNet~\cite{r12} use ground geometry to map image features to a fixed BEV grid. Long-SCOPE~\cite{r13} uses the same height-to-depth relation as Eq.~\eqref{eq:depth} to initialize dynamic 3D queries from 2D proposals in elevated views. In our detector, the projected center and height residual remain the prediction variables throughout decoding. We also use them for matching and regression. After decoding, we adjust the image point while holding the height residual fixed.

\lead{Spatial extent and supervision}
DETR3D, PETR, and StreamPETR~\cite{r2,r3,r14} decode centers within a predefined volume. Far3D~\cite{r15} extends this volume to detect more distant objects. In its StreamPETR experiments, increasing the training range from 50 to 150~m reduced mAP within 50~m from 34.3 to 31.8. Our experiment in Section~5.4 holds the training labels fixed as the volume grows.

A detector can also learn the spatial scale of a scene without explicit output bounds. The public Sparse4D configuration~\cite{r16,r17} restricts labels to a 55~m radius, initializes anchors by clustering training data, and performs matching and regression in metric coordinates. FCOS3D~\cite{r18} and Cube R-CNN~\cite{r19} estimate depth independently in each camera. MDHA~\cite{mdha} pairs the image coordinates of feature tokens with depths predicted within a fixed interval to form query proposals, then refines them as 3D anchors in the decoder. The extent of supervision also matters. LR3D~\cite{r20} reports a large drop in distant-object detection after removing 3D labels beyond 40~m. In LiDAR detection, Peri et al.~\cite{r21} found that a query detector trained at 100~m could lose nearly all detection accuracy when evaluated at a different range.

\lead{Matching and localization}
RayDETR~\cite{r22} augments the DETR3D matching cost and regression loss with the perpendicular distance from a prediction to the ray through the ground-truth center. It measures this distance in meters and applies an elliptical correction for object geometry. MonoDETR~\cite{r23} uses image-plane terms alone for monocular matching. We compute both center terms in image coordinates and relative height after assigning a view to each 3D center (Section~4.3).

\lead{Visibility and incomplete labels}
KITTI~\cite{r24}, Omni3D~\cite{r19}, and CARLA Drone~\cite{r25} account for image visibility when defining ground truth. The UAV3D benchmark description~\cite{r1} specifies a spatial extent but gives no visibility criterion. Griffin~\cite{r26} uses segmentation to remove poorly visible objects within a fixed region. Here we also examine visible cars beyond that region. Ignoring unlabeled regions is common in anchor-based training. The DETR-style~\cite{r27} implementations we use lack this option, so we implement it for unmatched queries. Iter-E2EDET~\cite{r28} uses a related approach for crowded 2D scenes.

\section{Task Definition}
\lead{Dataset and metrics}
We use the single-UAV split of UAV3D~\cite{r1}, a benchmark generated with CARLA~\cite{r29} and AirSim~\cite{r30}. Five synchronized cameras capture $800\times450$ images from an altitude of about 60~m. The front, rear, left, and right cameras point \degval{45} below the horizontal. The fifth points straight down. The sole category is \emph{car}. The training, validation, and test splits contain 700, 150, and 150 scenes, respectively. Each scene has 20 frames, giving 14,000 training frames and 3,000 frames in each evaluation split.

We compute average precision (AP) at horizontal center-distance thresholds of 0.5, 1, 2, and 4~m and report their mean (mAP). The benchmark combines mAP with mean translation, scale, and orientation errors (mATE, mASE, and mAOE) in the detection score
\[
\mathrm{NDS}=\frac{5\,\mathrm{mAP}+\sum_{e\in\{\mathrm{mATE},\,\mathrm{mASE},\,\mathrm{mAOE}\}}(1-\min(1,e))}{8}.
\]
Following the official evaluator, based on nuScenes~\cite{r31}, we compute AP over recall levels above 0.1. At each level we subtract 0.1 from precision, clip negative values to zero, and divide by 0.9 before averaging.

\lead{Official protocol}
The raw annotations include an average of 166 cars per frame, whether or not they are visible. The official loader measures horizontal offsets from the downward-facing camera and retains centers with $|x|,|y|<102.4$~m and $|z|<10$~m, where $z$ is the world elevation, irrespective of occlusion. We verified these conditions in the released code. The evaluator applies a further 150~m horizontal cutoff. The corners of the square are only 144.8~m from its center, so this cutoff removes no ground-truth cars. Both the export code and the evaluator apply the 150~m cutoff to predictions. An unmatched prediction outside the square but within 150~m therefore counts as a false positive.

\lead{Visible-car protocol}
We label a car as visible if its 3D center projects into at least one camera image and at least one pixel in its projected box belongs to the vehicle class in that view. We project the eight box corners, take their convex hull, and clip it to the image. We use the segmentation masks only to construct labels. The detector never receives them. We exclude annotations more than 10~m above or below the reference ground point, which account for 0.06\% of the otherwise visible cars and correspond to simulation artifacts. We impose no horizontal distance limit on the ground truth or predictions and use the same metrics as in the official protocol.

\begin{table}[!htb]\tstyle
\caption{Cars per frame across the training and validation splits. The two criteria select overlapping sets.}
\begin{tabular*}{\linewidth}{@{\extracolsep{\fill}}lrl@{}}\toprule
Criterion&Cars per frame&Composition\\\midrule
Official&48.7&16\% fail the visibility test\\
Visible cars&89.9&40.9 inside the official square and 49.0 outside (55\%)\\\bottomrule
\end{tabular*}
\end{table}
\begin{table}[!htb]\tstyle
\caption{Visible cars by horizontal distance on the validation split. Image size is the median length of the longer side of the 2D box.}
\begin{tabular*}{\linewidth}{@{\extracolsep{\fill}}lrrrrrr@{}}\toprule
Distance (m)&0--50&50--100&100--150&150--200&200--250&$\geq250$\\\midrule
Cars per frame&10.6&23.3&25.7&19.5&9.9&1.9\\
Image size (pixels)&33&23&16&12&11&11\\\bottomrule
\end{tabular*}
\end{table}

\lead{Visibility statistics}
Tables~1 and~2 summarize the two label sets. On the validation split alone, 54.8\% of the 91.0 visible cars per frame lie outside the official square. The median horizontal distance is 122~m, the 90th percentile is 209~m, and the maximum is 340~m.

The masks distinguish classes but do not identify individual vehicles. Pixels from another car can therefore satisfy the visibility test. To check how often this could matter, we removed the projected regions of all other cars before counting vehicle pixels. Only 0.71\% of visible validation cars lost all support (0.15\% inside the square and 1.18\% outside). Excluding all such cars changes the fraction outside from 54.8\% to 54.5\%.

We also measure the fraction of pixels in the projected region that belong to the vehicle class, taking the maximum across views that contain the projected center. This fraction is a proxy for visibility and can include pixels from other cars. Requiring a fraction above 0.1 or 0.3 leaves 84.4 or 77.0 cars per frame, of which 53.6\% or 51.8\% lie outside the square, respectively. Section~5.6 reports detection results under both thresholds.

\lead{Regional evaluation}
For a given distance interval or side of the official boundary, we filter ground truth and predictions independently by their own center positions before matching. A prediction and a car on opposite sides of a boundary can thus match in the overall evaluation while contributing no match to either regional score.

\section{Method}
\begin{figure}[!htb]\centering\includegraphics[width=1\linewidth]{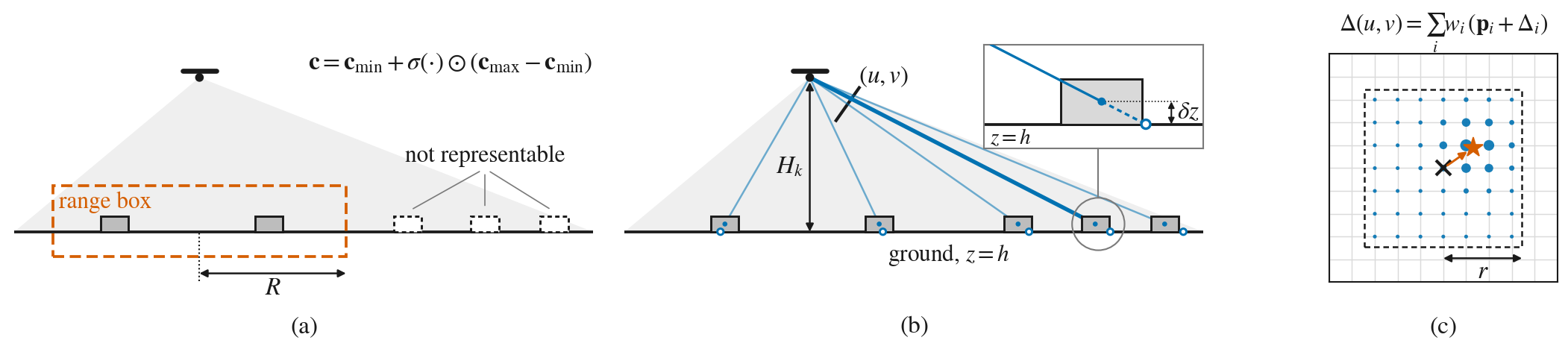}\caption{\textbf{Center prediction and refinement.} (a) Normalizing 3D coordinates to a fixed box excludes centers beyond its boundaries. (b) The projected center $(u,v)$ defines a viewing ray. Its intersection with the plane at height $h+\delta z$ gives the 3D center (filled dot). The thick ray is the one enlarged in the inset. The open circle marks the intersection at $h$. (c) A local grid of half-width $r$ in pixels, unrelated to the output half-width $R$ in (a), surrounds the decoder prediction (cross). A weighted average of sample offsets and learned corrections gives the refined location (star). Marker size indicates weight. The geometry is schematic.}\label{fig:2}\end{figure}

Given synchronized images from $N$ calibrated cameras and the UAV pose, we predict oriented 3D boxes. Each center is specified by two image coordinates and a vertical offset (Fig.~\ref{fig:2}).

\lead{Camera geometry}
Calibration specifies each camera's intrinsics and rigid transform to the UAV. We work in a gravity-aligned frame and measure all heights from a common origin. Camera $k$ has height $H_k$ above a reference plane of elevation $h$. We fix $h=0$ in world coordinates for every UAV3D scene. The detector uses neither a terrain map nor the ground elevation at each car. We compute camera poses from the mounting transforms and the ground-truth UAV position and attitude supplied by the simulator. In particular, camera height and attitude enter the reconstruction of each 3D center. Section~5.7 examines errors in these inputs.

\begin{figure}[!htb]\centering\includegraphics[width=1\linewidth]{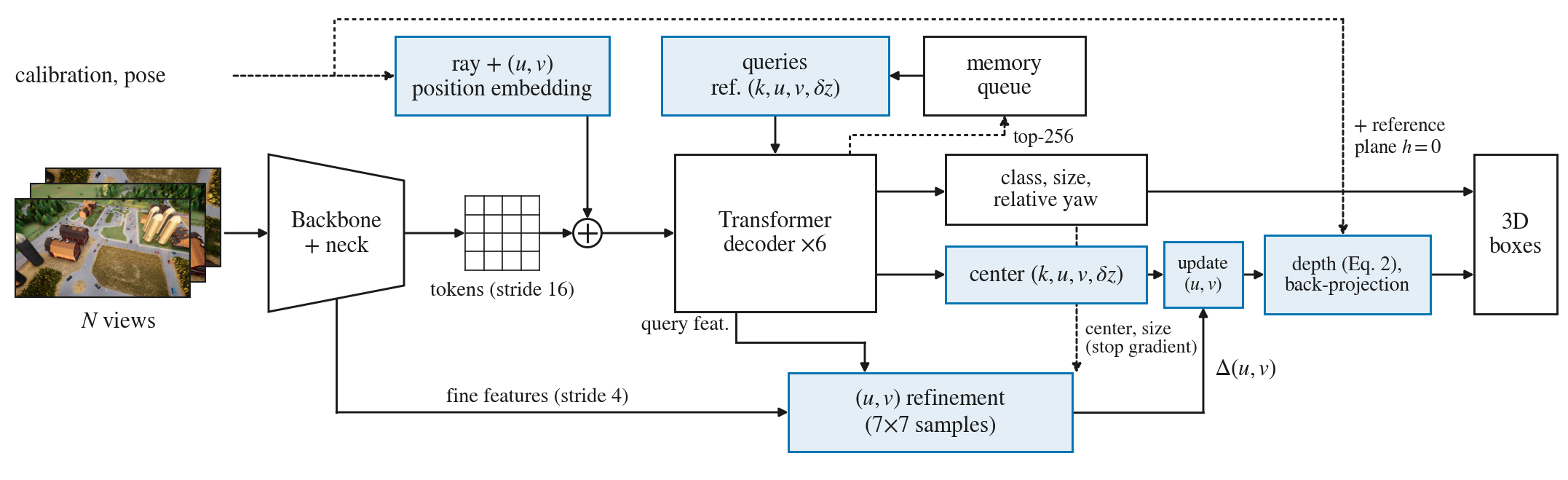}\caption{\textbf{Detector architecture.} Blue blocks indicate changes to StreamPETR. Dashed paths carry camera geometry, update the optional memory, or pass the center and size that set the refinement window. We show the stride-4 refinement branch used at inference. Refinement updates the image point, after which we recover depth using Eq.~\eqref{eq:depth} with the same height residual and the fixed reference plane ($h=0$). We convert relative yaw to the UAV frame at the refined center. For clarity, we omit the query positional embeddings and attention to the 768 older memory entries.}\label{fig:3}\end{figure}

\lead{Architecture}
As in StreamPETR~\cite{r14}, a six-layer decoder attends globally to stride-16 features from all views (Fig.~\ref{fig:3}). Each query predicts a class score, center, dimensions, and relative yaw. An auxiliary head predicts 2D boxes and projected centers from the same features. It provides supervision only and does not initialize queries.

\lead{Temporal memory}
The optional memory stores the 256 highest-scoring queries from each of the last four frames. The decoder propagates the most recent 256 as queries and attends to the other 768 as keys and values. We store centers in world coordinates before image-plane refinement. At the next frame we transform them using the new UAV pose and project them into the current views. We clear a slot if its center falls outside every image. At the start of each sequence, we zero the memory and initialize the 256 propagated queries at fixed, nonlearnable reference points. A sequence is a full 20-frame scene at evaluation and one half of a scene during training.

\subsection{Ground-Anchored Center Prediction}
A query encodes a center as $(k,u,v,\delta z)$, where $(u,v)$ is its projection in camera $k$ and $\delta z$ is the vertical displacement from the reference plane. We concatenate the views horizontally and encode the camera index in $\tilde u=(k+u/W)/N$, where $W$ is the image width, and recover it as $k=\lfloor N\tilde u\rfloor$. The five UAV3D views follow the order front, rear, left, right, and bottom, with $k=0,\ldots,4$. A query can move from one view to another between decoder layers without a separate camera classifier. MDHA~\cite{mdha} uses the same concatenated coordinate for the reference points of its attention. New queries start from learned reference points in this coordinate system.

Along the viewing ray through $(u,v)$, height varies linearly with optical-axis depth $d$,
\begin{equation}
z(d)=z_A+d\,z_B(u,v).
\end{equation}
Here $z_A$ is the camera center's elevation and $z_B$ is the vertical displacement per unit of optical-axis depth. With $p=(u,v,1)^\top$, intrinsic matrix $K$, and rotation $R$ from camera coordinates to the gravity-aligned frame, $z_B(u,v)=(RK^{-1}p)_z$. The camera height is $H_k=z_A-h$. We omit the camera index for clarity. Setting $z(d)=h+\delta z$ gives
\begin{equation}\label{eq:depth}
d=\frac{h+\delta z-z_A}{z_B(u,v)}.
\end{equation}
We back-project the image point at this depth to obtain the 3D center. Long-SCOPE~\cite[Eq.~(1)]{r13} uses the same relation to lift 2D proposals from elevated viewpoints. For rays near the horizon or intersections behind the camera, we lower-bound $|z_B|$ by $10^{-4}$ and clip $d$ to $[1\,\mathrm{m},100\,\mathrm{km}]$. We choose these numerical limits independently of the dataset and the label boundary.

The decoder operates on coordinates in $(0,1)$. We use $\tilde u$ and the image-normalized vertical coordinate, and map any finite height residual to this interval with
\begin{equation}\label{eq:height}
n=\sigma\!\left(\operatorname{asinh}\!\left(\frac{\delta z}{1\,\mathrm{m}}\right)\right),
\end{equation}
where $\sigma$ denotes the sigmoid function. The inverse is $\delta z=(1\,\mathrm{m})\sinh(\operatorname{logit} n)$, with $n$ clipped to $[10^{-5},1-10^{-5}]$ for numerical stability.

With a horizontal reference plane, $\delta z$ includes both the height of the center above the local road and any difference between road elevation and the plane. In the official UAV3D validation ground truth, 96.1\% of the annotated cars have their bottom centers within 1~m of the reference plane ($h=0$). Equation~\eqref{eq:depth} can also accommodate a per-ray reference $h(u,v)$ obtained by intersecting the ray with a terrain map. On a slope, that intersection can differ in elevation from the ground directly beneath the object. The residual would absorb the difference. We evaluate only the constant-plane formulation.

\subsection{Positional Embeddings}
Each image token and query has two positional embeddings. One encodes the viewing direction in a common frame aligned with the UAV heading and corrected for roll and pitch. We use the two horizontal components of the unit ray, which determine its direction for downward rays. The other encodes $(u,v)$ normalized within the individual image. Together, these terms describe where the camera is looking and where the point falls in that view. We use no separate camera embedding or discretized depth samples.

For image tokens, we pass the two terms through separate multilayer perceptrons (MLPs) and sum the outputs. For queries, we append $n$ from Eq.~\eqref{eq:height} to each term and apply a sinusoidal encoding before each MLP. Only the query embeddings carry height information.

\subsection{Matching and Regression in Observation Space}
For matching and regression, we express image coordinates in token units and the height residual in units of 1\% of the camera height above the reference plane. The resulting center coordinates are
\begin{equation}\label{eq:cells}
\left(\frac{\bar u}{s},\frac{v}{s},\frac{\delta z}{c}\right),
\qquad \bar u=kW+u,\quad s=16~\text{pixels},\quad c=0.01H_k.
\end{equation}
The geometry of a fixed ray motivates scaling the height error by $H_k$. Let $\rho$ be the horizontal distance from the point below the camera and $D=H_k-\delta z$ the vertical separation between the camera and the object center. A height error of magnitude $|\Delta\delta z|$ displaces the center horizontally by $\rho|\Delta\delta z|/D$. For a car near the ground, $D\approx H_k$, so $|\Delta\delta z|/H_k$ approximates the relative horizontal distance error when $\rho>0$.

\lead{Choosing a view}
The decoder and refinement stage use the view encoded by the query. For matching and regression, we first decode each prediction in 3D and then apply the same camera assignment rule independently to each predicted and ground-truth center. Among the views containing the projected center, we choose the one in which it falls closest to the image center, the criterion MDHA~\cite{mdha} uses to select its reference points. If a ground-truth center projects outside all images, we apply this rule to cameras with the point in front of them and retain its out-of-image coordinates.

Two nearby 3D points in overlapping views can fall on opposite sides of an assignment boundary. Their coordinates in the concatenated image can then be far apart, causing a discontinuity in the cost. We leave the cost unchanged in this case.

\lead{Objective}
The matching cost combines a focal classification term~\cite{r32} of weight 2 with an $L_1$ term of weight 0.25. The latter includes the center coordinates in Eq.~\eqref{eq:cells}, log box dimensions, and the sine and cosine of orientation. Each center component has weight 2 in matching and 7 in the regression loss. The training objective otherwise uses the same terms and weights. We use one-to-one matching without nonmaximum suppression and follow StreamPETR for query denoising~\cite{r33} and the remaining training settings.

\lead{Assignment agreement at inference}
Of the 273,008 visible cars in the validation split, 25.8\% project into at least two views. We pooled predictions across the split and retained the 273,008 highest scores from the single-frame model trained on visible cars (seed 0). For 232,839 cars (85.3\%), the nearest retained prediction lay within 2~m. Among these pairs, 0.12\% received different camera assignments. This diagnostic excludes cars without a nearby prediction and does not measure disagreement during training.

\subsection{Image-Plane Refinement}
In an oblique view, a one-pixel error can displace the estimated position of a distant car by several meters. At 150--200~m, the median car spans just 12 pixels along its longer side (Table~2), less than the stride of the decoder features. We therefore revisit the image around each predicted center before computing the final 3D box.

We combine backbone features at strides 4, 8, and 16 with the neck output to form three feature maps at the same strides. On each map, we sample a $7\times7$ grid centered on the predicted $(u,v)$. We set the half-width of the window to $fL/d$, where $f$ is the focal length in pixels, $L$ is the larger predicted horizontal box dimension, and $d$ is the predicted optical-axis depth. We clip the half-width to the interval from 8 pixels (half a token) to the image width. We clamp sample positions to the query's own image, so no sample reads from a neighboring view.

At sample $i$, the sampled feature and query feature predict a weight logit $a_i$ and a residual $\boldsymbol{\Delta}_i=(\Delta u_i,\Delta v_i)$. If $\mathbf p_i$ is the sample's offset from the grid center, the correction is
\[
\Delta(u,v)=\sum_i w_i(\mathbf p_i+\boldsymbol{\Delta}_i),\qquad
w_i=\frac{\exp(a_i)}{\sum_j\exp(a_j)}.
\]
We update only $(u,v)$ and recompute depth with Eq.~\eqref{eq:depth}. The height residual, box dimensions, class score, and relative yaw remain unchanged. DETR3D~\cite{r2} also samples projected features but updates a 3D reference point at each layer. Here the update acts on the image point after the decoder has finished.

\lead{Training and inference}
We stop gradients through the center and dimensions used to position and scale the window. We project the ground-truth center into the query's camera and omit pairs for which it lies behind the camera or outside the window. We apply an $L_1$ loss to the corrected image point in token units, with element weight 7 and loss weight 0.25, including for denoising queries. We sum the losses of the three branches with equal weights.

At inference we use only the stride-4 branch. With a temporal ResNet-101 model, this increases median latency from 44.9 to 47.6~ms per five-camera frame (200 runs on an H100, batch size 1, mixed precision).

\subsection{Orientation}
We predict yaw relative to the horizontal direction that projects upward in the image at the box center. We choose the reference camera using the assignment rule in Section~4.3, independently of the query's camera. The training target uses the ground-truth center. At inference, we convert the predicted angle to the UAV frame using the refined center. Refinement can therefore change the final yaw even though the predicted relative angle stays fixed.

\subsection{Ignoring Unlabeled Regions}
To study partial supervision, we optionally exclude unmatched queries in unlabeled areas from the background loss. At each decoder layer, we assign zero classification weight to an unmatched query if its predicted center lies beyond the labeled radius. For the auxiliary 2D head, we trace the ray through each token center to the reference plane. We zero the background weight if the intersection lies outside the radius or the ray misses the plane. Matched queries and box losses are unaffected.

\subsection{Spatial Scales and Numerical Limits}
The detector uses no predefined 3D output box, depth bins, or anchors clustered from training data. The numerical limits in Eq.~\eqref{eq:depth} and the scales used for height encoding (1~m), matching (16 pixels and $0.01H_k$), and refinement (minimum half-width of 8 pixels) are the same in every experiment. In the temporal model, the memory time embedding takes the distance traveled between frames, scaled by a fixed constant.

\section{Experiments}
\subsection{Experimental Setup}
\lead{Models}
Our default backbone is a ResNet-101 (R101)~\cite{r34} with deformable convolutions~\cite{r35,r36}, initialized from FCOS3D~\cite{r18}. Our ResNet-50 (R50) experiments in Tables~4a, 4c, 7, and 10 use ImageNet~\cite{r37} initialization, standard convolutions, and temporal memory. In the temporal configuration, the decoder receives 644 new and 256 propagated queries per frame. We retain the 300 highest-scoring predictions without a score threshold or spatial filter. Each protocol then applies its own evaluation rules.

The single-frame model uses 900 new queries, shuffles individual frames during training, and runs the entire detection head in single precision. The temporal model uses mixed precision in the head except for geometry. These differences in sample order and precision accompany all comparisons between the two configurations unless stated otherwise.

\lead{Optimization}
We train our models from their initial weights for 24 epochs (84,000 steps) without reusing UAV3D checkpoints. We use AdamW~\cite{r38} with a learning rate of $2\times10^{-4}$, a backbone multiplier of 0.25, weight decay of 0.01, a batch size of 4, and gradient clipping at 35. A 500-step warm-up precedes cosine decay. Training uses bfloat16 mixed precision with geometric operations in single precision. We keep the original $800\times450$ resolution and apply no resizing, cropping, rotation, or horizontal flipping.

\lead{Reporting}
We evaluate the final checkpoint of every completed run. We did not use the test set for model design or selection. Results refer to validation unless marked otherwise. For two seeds, $\pm$ denotes half the absolute difference between runs. For three seeds, it denotes the standard deviation.

\subsection{Results on the Official UAV3D Task}
On the official task, our single-frame model achieves 0.684 validation mAP and 0.678 test mAP (Table~3). On validation, it exceeds the PETR and DETR3D baselines we retrained (0.595 and 0.623). RayDETR~\cite{r22} reports higher single-frame scores for both its corrected DETR3D baseline (0.706) and RayDETR itself (0.726). The correction changes the feature configuration, so we list both DETR3D baselines.

Our temporal model achieves 0.758 mAP on validation and 0.755 on test, compared with 0.684 and 0.678 for our single-frame model. Unlike the published single-frame baselines in Table~3, it uses previous frames. On validation, our temporal model and RayDETR have similar translation errors (0.226 versus 0.228~m), but our model has a higher orientation error (0.050 versus 0.043~rad).

The concurrent GeoSem4D~\cite[Table~2]{geosem4d}, which fuses geometric and semantic evidence in a BEV representation and refines object states over time, reports 0.769 mAP and 0.801 NDS for a single UAV with an R101 backbone at $800\times450$ resolution.

\begin{table}[!htb]\tstyle
\caption{Official UAV3D results. The first six rows use a fixed output region and a single frame. Results attributed to UAV3D~\cite{r1} and RayDETR~\cite{r22} follow the respective papers. Retrained baselines use the official code and two seeds. Our single-frame and temporal models use two and three seeds, respectively. A dash indicates an unreported or unevaluated result.}
\setlength{\tabcolsep}{3pt}
\resizebox{\linewidth}{!}{\begin{tabular}{@{}llrrrrrr@{}}\toprule
&&\multicolumn{4}{c}{Validation}&\multicolumn{2}{c}{Test}\\\cmidrule(lr){3-6}\cmidrule(l){7-8}
Method&Backbone&mAP&NDS&mATE&mAOE&mAP&NDS\\\midrule
PETR~\cite{r3}, UAV3D&R50&0.581&0.632&0.625&0.064&0.575&0.627\\
PETR, retrained&R50&0.595&0.644&0.603&0.059&--&--\\
DETR3D~\cite{r2}, UAV3D&R101&0.618&0.671&0.494&0.070&0.610&0.665\\
DETR3D, retrained&R101&0.623&0.675&0.489&0.067&--&--\\
DETR3D, corrected~\cite{r22}&R101&0.706&0.763&--&--&0.701&0.760\\
RayDETR~\cite{r22}&R101&0.726&0.781&0.228&0.043&0.722&0.778\\\midrule
FoVDet3D (ours), single frame&R101&\pmval{0.684}{0.003}&\pmval{0.742}{0.002}&\pmval{0.283}{0.002}&\pmval{0.067}{0.001}&\pmval{0.678}{0.004}&\pmval{0.738}{0.003}\\
FoVDet3D (ours), temporal&R101&\pmval{0.758}{0.007}&\pmval{0.798}{0.006}&\pmval{0.226}{0.005}&\pmval{0.050}{0.001}&\pmval{0.755}{0.009}&\pmval{0.796}{0.007}\\\bottomrule
\end{tabular}}
\end{table}

\subsection{Ablation Studies}
\begin{table}[!htb]\tstyle\tabpart{4}{a}
\caption{Changes to the detection head in our implementation. Each row builds on the previous one. We use R50, temporal memory, and one seed, with no image-plane refinement (official protocol).}
\begin{tabular*}{\linewidth}{@{\extracolsep{\fill}}lrrr@{}}\toprule
Configuration&mAP&NDS&mATE\\\midrule
Fixed volume, metric matching and regression&0.608&0.662&0.468\\
+ Ground-anchored output and positional embeddings&0.670&0.712&0.381\\
+ Matching and regression in observation space&0.678&0.723&0.368\\\bottomrule
\end{tabular*}
\end{table}
\tabreset{4}
\lead{Center representation}
Changing the output coordinates and positional embeddings together accounts for most of the gain in Table~4a (0.062 mAP). Using these coordinates for matching and regression adds 0.008 in this run.

\begin{table}[!htb]\tstyle\tabpart{4}{b}
\caption{Refinement at three feature strides. All rows use the same temporal R101 checkpoint (seed 0, official protocol). Only the output used for evaluation changes.}
\begin{tabular*}{\linewidth}{@{\extracolsep{\fill}}lrrrr@{}}\toprule
Output&mAP&NDS&mATE&AP at 0.5~m\\\midrule
Before refinement&0.719&0.763&0.318&0.486\\
Stride 16&0.752&0.793&0.245&0.583\\
Stride 8&0.759&0.799&0.229&0.602\\
Stride 4 (final)&0.761&0.802&0.222&0.610\\\bottomrule
\end{tabular*}
\end{table}
\tabreset{4}
\lead{Refinement}
Correcting the projected center raises AP at 0.5~m from 0.486 to 0.610, while AP at 4~m changes from 0.895 to 0.896. The number and scores of predictions stay fixed. The improvement at the stricter threshold thus reflects more accurate localization. Even at stride 16, the same resolution as the decoder tokens, local refinement adds 0.033 mAP. The stride-4 output gains a further 0.009 (Table~4b). Since we train the branches jointly, the comparison measures the effect of selecting each output at inference.

\begin{table}[!htb]\tstyle\tabpart{4}{c}
\caption{Positional embeddings in an earlier implementation (R50, temporal, one seed, no refinement). Comparisons are confined to this table.}
\begin{tabular*}{\linewidth}{@{\extracolsep{\fill}}lrrr@{}}\toprule
Embedding&Ray direction&Within-view coordinates&Both\\\midrule
Validation mAP&0.599&0.604&0.650\\\bottomrule
\end{tabular*}
\end{table}
\tabreset{4}
\lead{Positional embeddings}
Combining ray direction and within-view coordinates outperforms either term alone (Table~4c). The current implementation uses both terms in the last row of Table~4a.

\subsection{Expanding the Output Region with Fixed Labels}
We retrained DETR3D and PETR from the initial weights in the official UAV3D configurations~\cite{r1}. At the original range (\mult{1}), our validation scores are within 0.005 and 0.014 mAP of the published results, respectively. We then doubled or quintupled the configured extent along all three axes. We kept the official training labels and evaluation protocol unchanged, so every run used the same cars.

\begin{table}[!htb]\tstyle
\caption{Effect of changing only the configured range (official protocol, 24 epochs). At \mult{1} and \mult{2}, parentheses give individual scores for the two seeds. At \mult{5}, we used one seed.}
\setlength{\tabcolsep}{3pt}
\begin{tabular*}{\linewidth}{@{\extracolsep{\fill}}llrrrrrr@{}}\toprule
Method&Range&mAP (seeds)&NDS&mATE&mAOE&AP at 0.5~m&AP at 4~m\\\midrule
DETR3D R101&\mult{1}&0.623 (0.623, 0.623)&0.675&0.489&0.067&0.240&0.911\\
&\mult{2}&0.566 (0.574, 0.559)&0.623&0.576&0.079&0.155&0.898\\
&\mult{5}&0.367&0.346&0.878&1.445&0.014&0.763\\\midrule
PETR R50&\mult{1}&0.595 (0.597, 0.594)&0.644&0.603&0.059&0.110&0.921\\
&\mult{2}&0.568 (0.567, 0.570)&0.622&0.624&0.070&0.094&0.910\\
&\mult{5}&0.000&\multicolumn{5}{c}{Zero mAP in both precision settings}\\\bottomrule
\end{tabular*}
\end{table}

Doubling the range reduces mAP by 0.057 for DETR3D and 0.027 for PETR (Table~5). Both drops exceed the observed variation across seeds. For DETR3D, AP falls by 0.085 at 0.5~m and by 0.013 at 4~m. For PETR, the corresponding drops are 0.016 and 0.011. At \mult{5}, DETR3D scores 0.367 mAP and its mean orientation error rises to 1.445. PETR scores 0.000 mAP in both half and single precision.

\subsection{Detection Across the Official Label Boundary}
A detector with no fixed output box can predict a center outside the official square. Does it learn to do so when the training labels stop at the boundary? We first examine the locations and scores of individual predictions, then evaluate all models against the same visible cars.

\begin{table}[!htb]\tstyle
\caption{Predictions near visible cars after training on official labels (temporal model, seed 0). For each car we retain the highest score within 2~m among all 300 predictions. A prediction may count for several cars. We report the median only for bins with at least 50 cars with a nearby prediction.}
\begin{tabular*}{\linewidth}{@{\extracolsep{\fill}}llrr@{}}\toprule
Location&Offset from boundary&Cars with a prediction within 2~m&Median score\\\midrule
Inside&$\geq40$~m&98\%&0.97\\
&5--10~m&94\%&0.96\\
&0--5~m&89\%&0.79\\\midrule
Outside&0--5~m&53\%&0.14\\
&5--10~m&14\%&0.03\\
&10--20~m&1.5\%&0.02\\
&$\geq20$~m&$\leq0.1$\%&--\\\bottomrule
\end{tabular*}
\end{table}

\begin{figure}[!htb]\centering\includegraphics[width=0.87\linewidth]{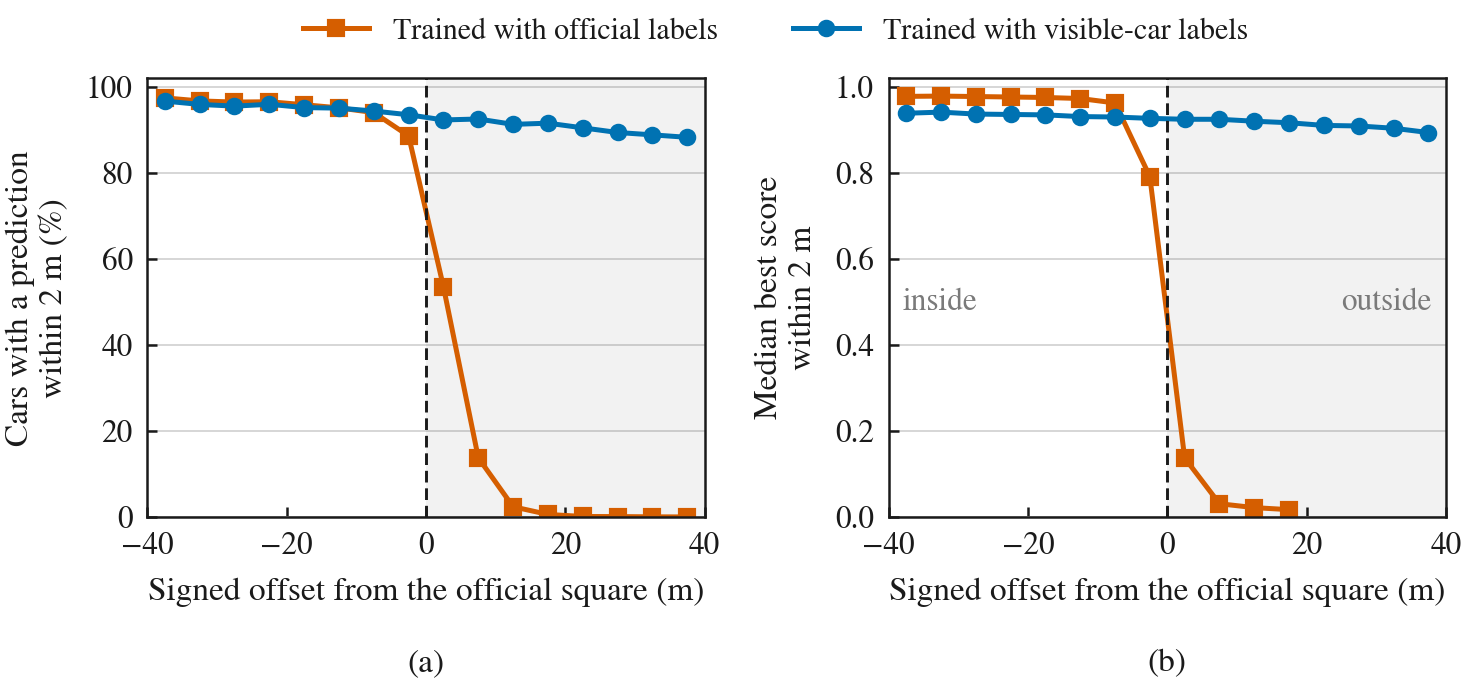}\caption{\textbf{Predictions on either side of the official square.} The horizontal axis shows the signed offset $\max(|x|,|y|)-102.4$~m in 5~m bins. Negative values lie inside. Both models use temporal memory and seed 0. (a) Fraction of visible cars with a prediction within 2~m. (b) Median of the highest score per such car, using the sample-size rule in Table~6.}\label{fig:4}\end{figure}

In the 5~m strip just inside the square, 89\% of visible cars have a prediction within 2~m. This fraction falls to 53\% in the first 5~m outside and to 14\% in the next 5~m (Table~6). The median score drops from 0.79 to 0.14 and then to 0.03. The decline disappears when we train the same architecture on all visible cars (Fig.~\ref{fig:4}).

Under the official labels, a visible car outside the square supplies no positive training example. A query that places a box near that car incurs a background classification loss unless it matches another labeled car. Switching to visible-car labels adds the visible cars outside the square and removes cars inside that fail the visibility test.

\begin{table}[!htb]\tstyle
\caption{Validation and test mAP after training with official labels. In each split, the first score uses the official protocol. The other three use visible cars, split by the official square. Our single-frame result averages two seeds. Our temporal model and the two official implementations use seed 0. Dashes mark models that we did not evaluate on the test split.}
\setlength{\tabcolsep}{3.5pt}
\begin{tabular*}{\linewidth}{@{\extracolsep{\fill}}lrrrrrrrr@{}}\toprule
&\multicolumn{4}{c}{Validation}&\multicolumn{4}{c}{Test}\\\cmidrule(lr){2-5}\cmidrule(l){6-9}
&&\multicolumn{3}{c}{Visible cars}&&\multicolumn{3}{c}{Visible cars}\\\cmidrule(lr){3-5}\cmidrule(l){7-9}
Model&Official&All&Inside&Outside&Official&All&Inside&Outside\\\midrule
FoVDet3D, temporal&0.761&0.330&0.843&0.000&0.758&0.334&0.839&0.000\\
FoVDet3D, single frame&0.684&0.296&0.756&0.000&0.678&0.299&0.751&0.000\\
Fixed volume, our code (R50)&0.608&0.255&0.676&0.000&--&--&--&--\\
DETR3D, official code (R101)&0.623&0.256&0.686&0.000&--&--&--&--\\
PETR, official code (R50)&0.597&0.242&0.648&0.000&--&--&--&--\\\bottomrule
\end{tabular*}
\end{table}

\lead{Zero AP despite predictions outside the square}
All five models score exactly zero outside the square on validation, as do our two models on test (Table~7). The three fixed-volume models cannot place a center there. Our temporal model does so for 19 of its 300 predictions per frame on average. For cars in the first 5~m outside the square with a nearby prediction, 92\% of the highest-scoring nearby centers also fall outside. Yet when we match only cars and predictions outside the square, recall reaches just 4.3\% even at 4~m. The two single-frame runs reach 4.0\% and 3.8\%. Since AP uses recall levels above 10\%, all four distance thresholds yield zero AP.

\subsection{Detection of All Visible Cars}
We now train our detector on all visible cars and evaluate each model on all visible cars in the validation and test splits. For DETR3D (R101), we vary the horizontal extent of the official implementation from $\pm102.4$ to $\pm204.8$ and $\pm307.2$~m. We keep the vertical extent at $\pm10$~m, which covers all retained annotations. We remove the 150~m cutoff at both export and evaluation.

Each DETR3D run uses the visible training cars whose centers fall within its output volume. The three volumes cover 45.2\%, 93.3\%, and 99.97\% of the visible validation cars, respectively. Only the two configuration lines specifying the range differ across runs. They also determine which training cars fall inside the volume, whereas Section~5.4 scaled all three axes with the training labels fixed. All DETR3D runs keep the single stride-32 feature level of the released UAV3D configuration. Our detector uses stride-16 features in the decoder and stride-4 features for the final correction.

\begin{table}[!htb]\tstyle\tabpart{8}{a}
\caption{Validation and test mAP on visible cars. Inside and outside refer to the official square. Distance bins use the horizontal distance from the UAV in meters. Our models have no fixed output volume. Both splits use the same checkpoints. We average two seeds for our single-frame and temporal models and for DETR3D \mult{2}, and three seeds for the temporal model with a single-precision head (FP32). We use one seed each for \mult{1} and \mult{3}. The coverage rows show the percentage of validation ground-truth centers covered by each volume, rounded to the nearest integer.}
\setlength{\tabcolsep}{3pt}
\resizebox{\linewidth}{!}{\begin{tabular}{@{}lrrrrrrrrr@{}}\toprule
& &\multicolumn{2}{c}{Official square}&\multicolumn{6}{c}{Horizontal distance (m)}\\\cmidrule(lr){3-4}\cmidrule(l){5-10}
Model&Overall&Inside&Outside&0--50&50--100&100--150&150--200&200--250&$\geq250$\\\midrule
\multicolumn{10}{@{}l}{\textit{Validation}}\\
FoVDet3D, single frame&\pmval{0.735}{0.010}&0.883&0.612&0.938&0.880&0.761&0.602&0.429&0.319\\
\quad Before refinement&\pmval{0.622}{0.018}&0.839&0.465&0.927&0.838&0.654&0.444&0.280&0.180\\
FoVDet3D, temporal&\pmval{0.697}{0.003}&0.872&0.558&0.936&0.869&0.724&0.543&0.366&0.247\\
FoVDet3D, temporal (FP32)&\pmval{0.723}{0.053}&0.883&0.591&0.941&0.880&0.752&0.579&0.394&0.261\\\midrule
DETR3D \mult{1}&0.269&0.710&0.000&0.857&0.693&0.087&0.000&0.000&0.000\\
DETR3D \mult{2}&\pmval{0.410}{0.010}&0.620&0.234&0.770&0.598&0.378&0.236&0.049&0.000\\
DETR3D \mult{3}&0.176&0.295&0.088&0.397&0.281&0.149&0.077&0.035&0.014\\\midrule
Coverage (\%), \mult{1}&45&100&0&100&100&28&0&0&0\\
Coverage (\%), \mult{2}&93&100&88&100&100&100&100&56&10\\
Coverage (\%), \mult{3}&100&100&100&100&100&100&100&100&99\\\midrule
\multicolumn{10}{@{}l}{\textit{Test}}\\
FoVDet3D, single frame&\pmval{0.733}{0.010}&0.883&0.607&0.939&0.877&0.766&0.589&0.420&0.282\\
\quad Before refinement&\pmval{0.621}{0.017}&0.838&0.460&0.927&0.836&0.658&0.434&0.272&0.160\\
FoVDet3D, temporal&\pmval{0.697}{0.004}&0.873&0.555&0.940&0.869&0.733&0.534&0.360&0.218\\
FoVDet3D, temporal (FP32)&\pmval{0.723}{0.053}&0.885&0.588&0.943&0.882&0.758&0.569&0.384&0.226\\\midrule
DETR3D \mult{1}&0.270&0.703&0.000&0.852&0.689&0.093&0.000&0.000&0.000\\
DETR3D \mult{2}&\pmval{0.409}{0.010}&0.613&0.235&0.766&0.594&0.375&0.235&0.054&0.000\\
DETR3D \mult{3}&0.175&0.291&0.087&0.391&0.279&0.147&0.077&0.036&0.015\\\bottomrule
\end{tabular}}
\end{table}
\tabreset{8}

\lead{Changing the training labels}
With the architecture, training settings, and evaluation cars fixed, switching to visible-car labels raises single-frame mAP from 0.296 to 0.735 (Tables~7 and~8a). The largest change occurs outside the official square, where mAP rises from 0.000 to 0.612. Inside, it rises from 0.756 to 0.883. On the test split, the corresponding scores are 0.299 and 0.733 overall, 0.000 and 0.607 outside, and 0.751 and 0.883 inside. The two label sets also differ inside the square because the visible-car labels exclude cars that fail the visibility test. Under this evaluation protocol, a prediction near an excluded car counts as a false positive unless it matches another car. We do not separate the effects of the two label changes.

\lead{Expanding the DETR3D volume}
DETR3D performs best inside the official square at \mult{1} (0.710 mAP) and best overall at \mult{2} (0.410). The \mult{2} model scores 0.620 inside and 0.234 outside. At \mult{3}, nearly all cars fall within the volume, yet the scores drop to 0.295 and 0.088. Training completed at this setting, but the loss plateaued at a high value. The test scores follow the same order: 0.270, 0.409, and 0.175 overall for \mult{1}, \mult{2}, and \mult{3}.

\begin{table}[!htb]\tstyle\tabpart{8}{b}
\caption{Localization on the full visible-car validation set. AP columns use horizontal center-distance thresholds in meters. The checkpoints and seed counts match the validation rows of Table~8a.}
\begin{tabular*}{\linewidth}{@{\extracolsep{\fill}}lrrrrr@{}}\toprule
Model&mATE (m)&AP at 0.5~m&AP at 1~m&AP at 2~m&AP at 4~m\\\midrule
FoVDet3D, single frame&0.338&0.479&0.723&0.840&0.897\\
\quad Before refinement&0.483&0.273&0.560&0.773&0.881\\
FoVDet3D, temporal&0.355&0.449&0.671&0.797&0.871\\\midrule
DETR3D \mult{1}&0.464&0.098&0.248&0.346&0.382\\
DETR3D \mult{2}&0.698&0.058&0.264&0.559&0.758\\
DETR3D \mult{3}&0.966&0.000&0.054&0.228&0.424\\\bottomrule
\end{tabular*}
\end{table}
\tabreset{8}

\begin{figure}[!htb]\centering\includegraphics[width=0.60\linewidth]{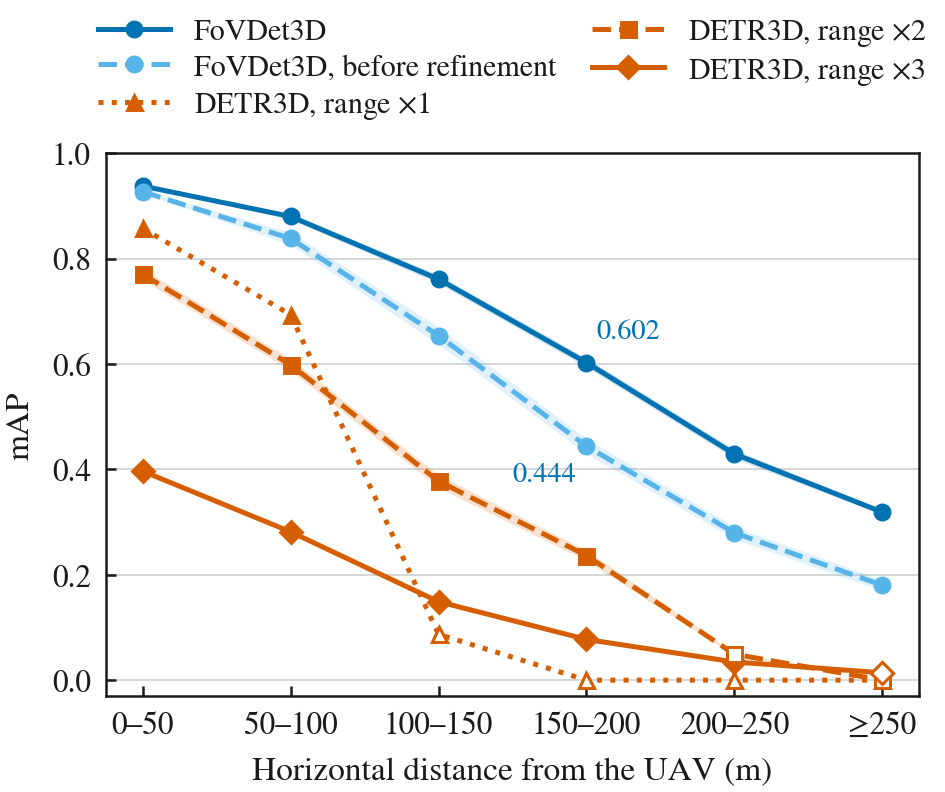}\caption{\textbf{Validation mAP by distance on the visible-car task.} The solid blue curve shows our single-frame output and the dashed blue curve shows the same model before refinement. Shading spans the two seeds for these curves and DETR3D \mult{2}. Hollow markers indicate incomplete coverage of the ground-truth centers in a bin. Labels give our two scores at 150--200~m.}\label{fig:5}\end{figure}

\begin{figure}[!htb]\centering\includegraphics[width=0.92\linewidth]{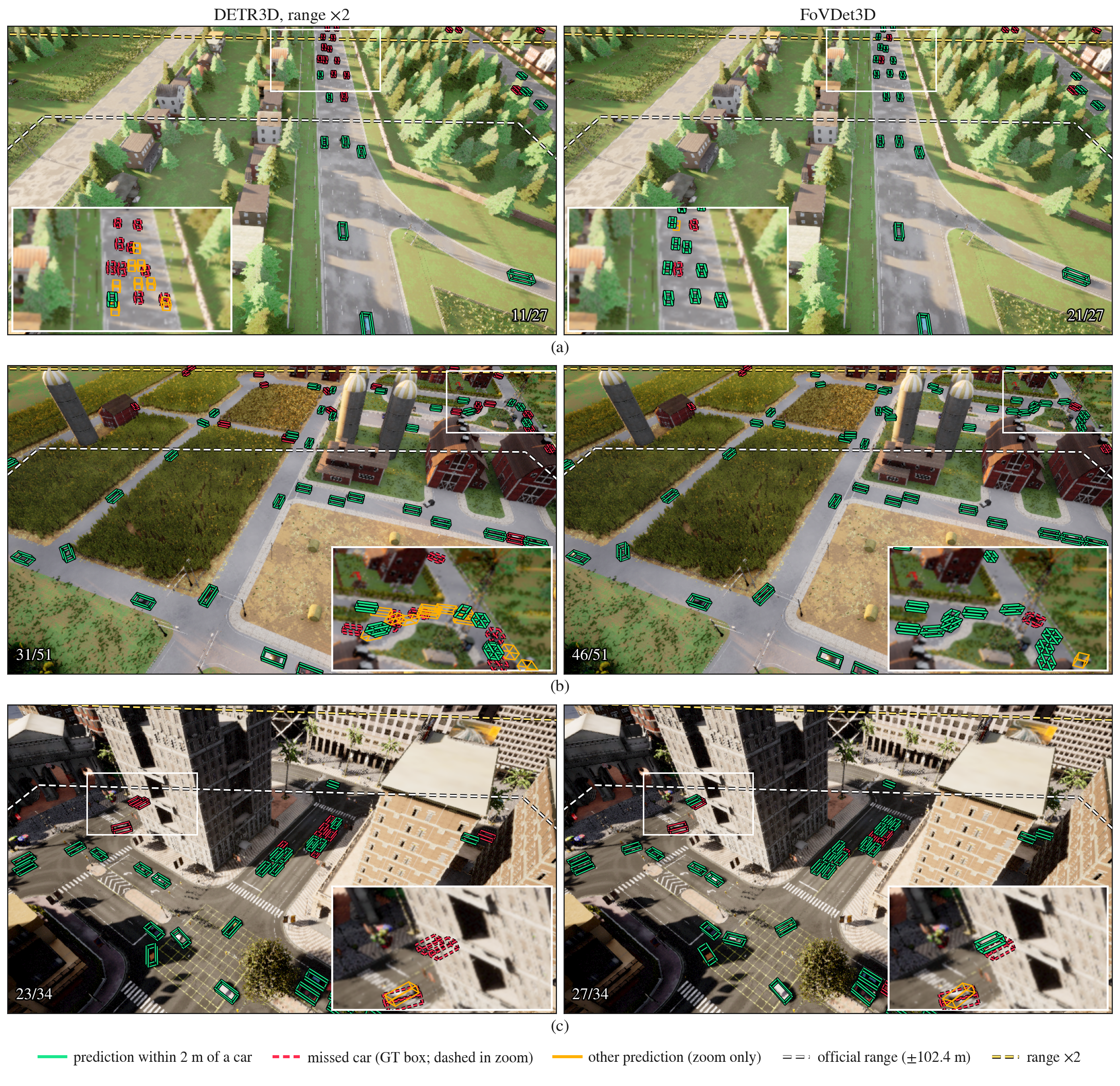}\caption{\textbf{Front-camera detections on the visible-car task.} Left, DETR3D \mult{2}. Right, our single-frame model. Green boxes mark predictions within 2~m of a ground-truth center, red boxes mark missed cars (dashed in the insets), and orange boxes in the insets show other predictions. White and yellow dashed lines mark the original and doubled boundaries. Counts show how many of the visible cars in the front view were detected. For this visualization, we retained each model's 273,008 highest-scoring predictions across validation (Section~4.3). We selected (a) for its many distant cars and (b,c) at the median and 10th percentile of the per-frame difference in detected cars between our model and DETR3D \mult{2}. Selection counts each car once across all five views, so the front-view counts alone need not reflect that ranking.}\label{fig:6}\end{figure}

\lead{Where refinement helps}
DETR3D \mult{2} covers every car within 200~m. Our single-frame model scores higher in all four bins even before refinement (Fig.~\ref{fig:5}). At 150--200~m, DETR3D \mult{2} scores 0.236 mAP. Our model scores 0.444 before refinement and 0.602 afterward. The gain from refinement is 0.158 in this bin, compared with 0.011 within 50~m. Over the full validation set, refinement adds 0.113 mAP. AP rises from 0.273 to 0.479 at 0.5~m and from 0.881 to 0.897 at 4~m (Table~8b). Figure~\ref{fig:6} shows examples from the same camera views.

Our single-frame model outperforms DETR3D \mult{2} for both seeds. Even within 200~m, however, the models differ in feature resolution, implementation, and use of geometric information. Our model uses the simulator's UAV attitude and altitude directly to recover 3D centers. We also tried replacing the head within our own implementation. One run diverged and two had yet to converge by the end of training (Appendix~A).

\lead{Single-frame and temporal detection}
On the official task, the temporal model scores 0.758 mAP and the single-frame model 0.684. On the visible-car task, their mean scores are 0.697 and 0.735, and the temporal advantage is gone. The distant cars added to the evaluation do not account for this. Table~8c restricts both evaluations to the same visible cars inside the official square. With official training labels, the temporal model scores 0.843 and the single-frame model 0.756. With visible-car training labels, the corresponding scores are 0.872 and 0.883. With the evaluated cars held fixed, the advantage is thus present under the official training labels and absent under the visible-car labels.

\begin{table}[!htb]\tstyle\tabpart{8}{c}
\caption{Validation mAP by training label set. Each task column uses its own protocol. Both inside columns use the same visible cars inside the official square. The official temporal score averages three seeds and its inside score uses seed 0. The temporal configuration with a single-precision (FP32) head uses three seeds. All other reported configurations use two seeds.}
\begin{tabular*}{\linewidth}{@{\extracolsep{\fill}}lrrrr@{}}\toprule
&\multicolumn{2}{c}{Official labels}&\multicolumn{2}{c}{Visible-car labels}\\\cmidrule(lr){2-3}\cmidrule(l){4-5}
Model&Official task&Inside&Visible-car task&Inside\\\midrule
Single frame&\pmval{0.684}{0.003}&0.756&\pmval{0.735}{0.010}&0.883\\
Temporal&\pmval{0.758}{0.007}&0.843&\pmval{0.697}{0.003}&0.872\\
Temporal, FP32 head&--&--&\pmval{0.723}{0.053}&0.883\\\bottomrule
\end{tabular*}
\end{table}
\tabreset{8}

The temporal runs with a single-precision head show the largest spread (0.739, 0.665, and 0.767 over three seeds). We did not isolate the cause. The two configurations also differ in sample order and precision (Section~5.1). All three configurations outperform DETR3D \mult{2} in each of the four bins below 200~m.

\lead{Stricter visibility criteria}
Our default rule accepts a projected box containing just one vehicle pixel. We reuse the predictions from seed 0 and raise the required fraction of vehicle pixels to 0.1 or 0.3. Before matching, we discard predictions within 2~m of any excluded car, even if a retained car is closer. We also repeat the evaluation keeping all predictions. Our single-frame model scores higher than DETR3D \mult{2} under both treatments and all three criteria (Table~8d).

\begin{table}[!htb]\tstyle\tabpart{8}{d}
\caption{Effect of the visibility threshold on validation mAP (seed 0). The main scores exclude predictions within 2~m of removed cars at all four AP thresholds. The last column gives the gap when retaining those predictions. Outside denotes the fraction of cars outside the official square.}
\begin{tabular*}{\linewidth}{@{\extracolsep{\fill}}lrrrrrr@{}}\toprule
Threshold&Cars/frame&Outside&FoVDet3D&DETR3D \mult{2}&Gap&Gap, all kept\\\midrule
$>0$&91.0&54.8\%&0.745&0.400&0.345&0.345\\
$>0.1$&84.4&53.6\%&0.788&0.424&0.364&0.362\\
$>0.3$&77.0&51.8\%&0.822&0.446&0.376&0.352\\\bottomrule
\end{tabular*}
\end{table}
\tabreset{8}

\lead{Extrapolation beyond the labeled radius}
We trained a temporal model on visible cars within a radius of 102.4~m and ignored unmatched queries beyond it (Section~4.6). This model still produced an average of 91 predictions per frame beyond 150~m. Yet only 1.9\% of visible cars there had a prediction within 2~m, compared with 82\% for the model trained on all visible cars (Table~9).

\begin{table}[!htb]\tstyle
\caption{Partial supervision (temporal model, one seed, visible-car validation protocol). The first two scores split mAP at a radius of 102.4~m. Beyond 150~m, we report predictions per frame and the fraction of 94,158 visible cars with a prediction within 2~m, using all 300 refined predictions per frame.}
\setlength{\tabcolsep}{3pt}
\begin{tabular*}{\linewidth}{@{\extracolsep{\fill}}lrrrr@{}}\toprule
&\multicolumn{2}{c}{mAP at 102.4~m radius}&\multicolumn{2}{c}{Beyond 150~m}\\\cmidrule(lr){2-3}\cmidrule(l){4-5}
Training labels&Inside&Outside&Predictions/frame&Cars covered\\\midrule
All visible cars&0.884&0.578&114&82\%\\
Visible within radius, rest ignored&0.909&0.000&91&1.9\%\\
Official square, rest background&0.875&0.004&10&0.0\%\\\bottomrule
\end{tabular*}
\end{table}

Beyond the training radius, recall reaches 8.9\% at the 2~m threshold and 12.7\% at 4~m, with 5\% precision at the latter operating point. At thresholds up to 2~m, recall never reaches the evaluator's 10\% minimum. At 4~m, precision is at most 5.3\% in the recall bins above 10\%. All four AP values are therefore zero. The last two rows of Table~9 differ in label coverage because the square extends beyond the circle at its corners.

\subsection{Sensitivity to Altitude and Attitude Errors}
We perturbed only the navigation inputs to the trained detectors and evaluated their predictions in the true coordinate frame under the official protocol. Each bias in Table~10 is constant across frames. We also tested framewise altitude noise. Reversing the sign of a bias gave similar results. A $-0.5$~m altitude bias reduced mAP by 0.161, and a $-0.5^\circ$ pitch bias reduced it by 0.171.

\begin{table}[!htb]\tstyle
\caption{Sensitivity to navigation errors on the official validation task. The first row gives mAP with the simulator pose. Subsequent rows give changes in mAP without retraining. Both models use temporal memory. We use seed 0 for our R101 model. Dashes indicate unmeasured conditions.}
\begin{tabular*}{\linewidth}{@{\extracolsep{\fill}}lrr@{}}\toprule
Input perturbation&FoVDet3D (R101)&Fixed volume, our code (R50)\\\midrule
None (mAP)&0.761&0.608\\\midrule
Altitude $+0.1$~m (0.16\%)&$-0.005$&--\\
Altitude $+0.25$~m (0.4\%)&$-0.042$&--\\
Altitude $+0.5$~m (0.8\%)&$-0.162$&--\\
Altitude $+1$~m (1.6\%)&$-0.334$&$-0.001$\\
Pitch \degval{0.1}&$-0.009$&--\\
Pitch \degval{0.2}&$-0.040$&--\\
Pitch \degval{0.5}&$-0.172$&$-0.007$\\
Yaw \degval{1}&$-0.0003$&--\\
Framewise altitude noise ($\sigma=0.5$~m)&$-0.120$&--\\\bottomrule
\end{tabular*}
\end{table}

A 1~m altitude bias lowers mAP from 0.761 to 0.427. The loss is concentrated at tight matching thresholds. AP falls from 0.610 to 0.000 at 0.5~m and from 0.726 to 0.084 at 1~m. At 2 and 4~m, it falls from 0.813 to 0.738 and from 0.896 to 0.886, respectively. This pattern is consistent with a systematic displacement of detected centers. Linear interpolation between adjacent measurements puts a 0.01 mAP drop at roughly 0.12~m of altitude error (0.19\% of a typical 63~m camera height) or \degval{0.10} of pitch error.

The geometry explains why distance matters. For a fixed image point and predicted height, let $\Delta H$ denote a camera height error and $\Delta\theta$ an error in the ray's depression angle in radians. Using $\rho$ and $D$ from Section~4.3, the first-order magnitudes of the resulting horizontal errors are
\[
|\Delta\rho_H|\approx\frac{\rho}{D}|\Delta H|,
\qquad
|\Delta\rho_\theta|\approx\frac{\rho^2+D^2}{D}|\Delta\theta|.
\]
Both grow with distance for a fixed vertical separation. MonoFHD~\cite{r5} also reports sensitivity to flight-height noise. A yaw bias rotates the scene about the vertical axis and leaves the ray intersection unchanged relative to the UAV. A \degval{1} yaw bias changes mAP by only $-0.0003$.

The fixed-volume baseline predicts in the UAV frame and uses the UAV pose only to align temporal memory. Its mAP drops by 0.001 under a 1~m altitude bias and by 0.007 under a \degval{0.5} pitch bias. We have not measured pose sensitivity on the visible-car task.

\section{Limitations}
\lead{Geometry}
UAV3D covers simulated, nearly flat terrain at flight altitudes of 61--66~m. The farthest visible validation car is 340~m away. This narrow altitude range gives little evidence about the benefit of scaling height errors with camera height. We have yet to evaluate the detector over uneven terrain, at kilometer-scale distances, or across wider variations in altitude, attitude, and field of view. The pose experiment covers the official task only and excludes errors in camera mounting angles.

\lead{Visibility and supervision}
Class masks cannot establish which car produced a pixel. The stricter visibility tests preserve the ranking in Table~8d, but use one seed. Changing the labels simultaneously adds visible cars outside the square and removes cars inside it. The two partial-supervision experiments also use different boundaries. Their maximum recall values at 4~m (4.3\% outside the square and 12.7\% beyond the radius) cannot establish how much ignoring unmatched queries helps.

\lead{Comparisons}
DETR3D was the only external baseline we trained with visible-car labels, and we used the official implementation without retuning it. The PETR results in Table~7 come from a model trained on the official labels. The comparison spans differences in representation, feature resolution, refinement, and access to pose information during decoding. Even the output before refinement comes from a jointly trained model. These experiments leave open how much of the gain comes from the center representation alone and why the temporal model shows no average gain on the visible-car task. Tables~4a and~4c, the \mult{5} settings in Table~5, and DETR3D \mult{1} and \mult{3} in Table~8a each use one seed.

\section{Conclusion}
We presented FoVDet3D, a multi-camera 3D detector that locates a car by predicting where its center projects in an image and how high it lies above a reference plane. The same coordinates support matching, regression, and a final image-plane correction without fixing a 3D output region in advance. On both the validation and test splits of the UAV3D visible-car task, this correction improves mAP by about 0.01 within 50~m and about 0.16 at 150--200~m.

Without supervision beyond the official square, the detector still places boxes there, but recall remains low. Training on all visible cars raises mAP outside the square from 0.000 to 0.612 on the same validation cars. The reconstruction is sensitive to altitude and pitch errors. Our experiments use a single horizontal reference plane, and the sensitivity measurements cover the official evaluation region only. How errors in camera pose and terrain elevation interact at longer distances remains open.

\clearpage
\appendix
\section{Experiments with a Fixed-Volume Head}
We replaced the 3D head in our temporal model with a StreamPETR-style head~\cite{r14} that normalizes $(x,y,z)$ to a fixed volume, embeds discrete depth samples, and uses metric matching and regression without image-plane refinement. We kept the R101 backbone, initialization, memory, and training schedule. Each run used the visible cars inside its own horizontal extent as labels and the full visible-car validation protocol for evaluation. We used one seed per configuration.

\begin{center}\small
\setlength{\tabcolsep}{4pt}\renewcommand{\arraystretch}{1.15}
\begin{tabular}{@{}llrp{0.46\linewidth}@{}}\toprule
Horizontal extent&Learning rate&mAP&Training outcome\\\midrule
\mult{3} ($\pm307.2$~m)&$2\times10^{-4}$&0.098&Validation score still rising at step 84,000.\\
\mult{2} ($\pm204.8$~m)&$2\times10^{-4}$&0.000&Loss spiked near step 18,600 and never recovered.\\
\mult{2} ($\pm204.8$~m)&$1\times10^{-4}$&0.089&Training remained stable, but the validation score was still rising at step 84,000.\\\bottomrule
\end{tabular}
\end{center}

At the original extent, the same head with an R50 backbone reached 0.608 mAP on the official task (Table~4a). The first two runs above retained that learning rate and gradient clipping threshold. The third run used half the learning rate and remained stable. It scored 0.142 inside the official square and 0.051 outside. We exclude all three runs from the main comparison because one diverged and the other two had yet to converge.

\begingroup
\small
\fontsize{9pt}{10.6pt}\selectfont
\let\oldbib\thebibliography
\renewcommand{\thebibliography}[1]{\oldbib{#1}\setlength{\parsep}{0pt}\setlength{\itemsep}{2.5pt plus 1pt}}

\endgroup

\begin{thebibliography}{99}
\bibitem{r1} H. Ye, R. Sunderraman, and S. Ji, ``UAV3D: A large-scale 3D perception benchmark for unmanned aerial vehicles,'' in Proc. Adv. Neural Inf. Process. Syst. (NeurIPS), vol. 37, 2024, pp. 55425--55442.
\bibitem{r2} Y. Wang, V. Guizilini, T. Zhang, Y. Wang, H. Zhao, and J. Solomon, ``DETR3D: 3D object detection from multi-view images via 3D-to-2D queries,'' in Proc. Conf. Robot Learn. (CoRL), vol. 164, 2022, pp. 180--191.
\bibitem{r3} Y. Liu, T. Wang, X. Zhang, and J. Sun, ``PETR: Position embedding transformation for multi-view 3D object detection,'' in Proc. Eur. Conf. Comput. Vis. (ECCV), 2022, pp. 531--548.
\bibitem{r4} X. Chen, M. Chen, S. Tang, Y. Niu, and J. Zhu, ``MOSE: Boosting vision-based roadside 3D object detection with scene cues,'' 2024, arXiv:2404.05280.
\bibitem{r5} H. Dong, H. Tuo, L. Wang, and H. Zhou, ``MonoFHD: Leveraging flight height data for UAV monocular 3D object detection,'' Aerosp. Syst., 2026, doi: 10.1007/s42401-025-00437-y.
\bibitem{r6} L. Yang et al., ``BEVHeight: A robust framework for vision-based roadside 3D object detection,'' in Proc. IEEE/CVF Conf. Comput. Vis. Pattern Recognit. (CVPR), 2023, pp. 21611--21620.
\bibitem{r7} L. Yang et al., ``MonoGAE: Roadside monocular 3D object detection with ground-aware embeddings,'' IEEE Trans. Intell. Transp. Syst., vol. 25, no. 11, pp. 17587--17601, Nov. 2024.
\bibitem{r8} A. Kumar, Y. Guo, Z. Zhang, X. Huang, L. Ren, and X. Liu, ``CHARM3R: Towards unseen camera height robust monocular 3D detector,'' in Proc. IEEE/CVF Int. Conf. Comput. Vis. (ICCV), 2025, pp. 8777--8788.
\bibitem{r9} Z. Kuang, R. Ding, H. Wang, X. Zheng, M. Yang, and G. Hua, ``CoIn3D: Revisiting configuration-invariant multi-camera 3D object detection,'' in Proc. IEEE/CVF Conf. Comput. Vis. Pattern Recognit. (CVPR), 2026, pp. 40437--40446.
\bibitem{r10} D. B. Barber, J. D. Redding, T. W. McLain, R. W. Beard, and C. N. Taylor, ``Vision-based target geo-location using a fixed-wing miniature air vehicle,'' J. Intell. Robot. Syst., vol. 47, no. 4, pp. 361--382, 2006.
\bibitem{r11} Z. Wang et al., ``Drones help drones: A collaborative framework for multi-drone object trajectory prediction and beyond,'' in Proc. Adv. Neural Inf. Process. Syst. (NeurIPS), vol. 37, 2024, pp. 64604--64628.
\bibitem{r12} P. Tian et al., ``UCDNet: Multi-UAV collaborative 3-D object detection network by reliable feature mapping,'' IEEE Trans. Geosci. Remote Sens., vol. 63, pp. 1--16, 2025, doi: 10.1109/TGRS.2024.3517594.
\bibitem{r13} J. Wang et al., ``Long-SCOPE: Fully sparse long-range cooperative 3D perception,'' in Proc. IEEE/CVF Conf. Comput. Vis. Pattern Recognit. (CVPR), 2026, pp. 11558--11568.
\bibitem{r14} S. Wang, Y. Liu, T. Wang, Y. Li, and X. Zhang, ``Exploring object-centric temporal modeling for efficient multi-view 3D object detection,'' in Proc. IEEE/CVF Int. Conf. Comput. Vis. (ICCV), 2023, pp. 3598--3608.
\bibitem{r15} X. Jiang et al., ``Far3D: Expanding the horizon for surround-view 3D object detection,'' in Proc. AAAI Conf. Artif. Intell., vol. 38, no. 3, 2024, pp. 2561--2569.
\bibitem{r16} X. Lin, T. Lin, Z. Pei, L. Huang, and Z. Su, ``Sparse4D: Multi-view 3D object detection with sparse spatial-temporal fusion,'' 2022, arXiv:2211.10581.
\bibitem{r17} X. Lin, Z. Pei, T. Lin, L. Huang, and Z. Su, ``Sparse4D v3: Advancing end-to-end 3D detection and tracking,'' 2023, arXiv:2311.11722.
\bibitem{r18} T. Wang, X. Zhu, J. Pang, and D. Lin, ``FCOS3D: Fully convolutional one-stage monocular 3D object detection,'' in Proc. IEEE/CVF Int. Conf. Comput. Vis. Workshops (ICCVW), 2021, pp. 913--922.
\bibitem{r19} G. Brazil, A. Kumar, J. Straub, N. Ravi, J. Johnson, and G. Gkioxari, ``Omni3D: A large benchmark and model for 3D object detection in the wild,'' in Proc. IEEE/CVF Conf. Comput. Vis. Pattern Recognit. (CVPR), 2023, pp. 13154--13164.
\bibitem{mdha} M. Adeline, J. Y. Loo, and V. M. Baskaran, ``MDHA: Multi-scale deformable transformer with hybrid anchors for multi-view 3D object detection,'' in Proc. IEEE/RSJ Int. Conf. Intell. Robots Syst. (IROS), 2024, pp. 2668--2675.
\bibitem{r20} Z. Yang, Z. Yu, C. Choy, R. Wang, A. Anandkumar, and J. M. Alvarez, ``Improving distant 3D object detection using 2D box supervision,'' in Proc. IEEE/CVF Conf. Comput. Vis. Pattern Recognit. (CVPR), 2024, pp. 14853--14863.
\bibitem{r21} N. Peri, M. Li, B. Wilson, Y.-X. Wang, J. Hays, and D. Ramanan, ``An empirical analysis of range for 3D object detection,'' in Proc. IEEE/CVF Int. Conf. Comput. Vis. Workshops (ICCVW), 2023, pp. 4076--4085.
\bibitem{r22} M. Feng, H. Yu, X. Dang, and Z. Li, ``RayDETR: Ray-based geometric consistency for UAV multi-view 3D object detection,'' IEEE Signal Process. Lett., vol. 33, pp. 2180--2184, 2026.
\bibitem{r23} R. Zhang et al., ``MonoDETR: Depth-guided transformer for monocular 3D object detection,'' in Proc. IEEE/CVF Int. Conf. Comput. Vis. (ICCV), 2023, pp. 9121--9132.
\bibitem{r24} A. Geiger, P. Lenz, and R. Urtasun, ``Are we ready for autonomous driving? The KITTI vision benchmark suite,'' in Proc. IEEE Conf. Comput. Vis. Pattern Recognit. (CVPR), 2012, pp. 3354--3361.
\bibitem{r25} J. Meier, L. Scalerandi, O. Dhaouadi, J. Kaiser, N. Araslanov, and D. Cremers, ``CARLA Drone: Monocular 3D object detection from a different perspective,'' in Pattern Recognition (Lecture Notes in Computer Science). Cham, Switzerland: Springer, 2025, pp. 137--152.
\bibitem{r26} J. Wang et al., ``Griffin: Aerial-ground cooperative detection and tracking dataset and benchmark,'' in Proc. AAAI Conf. Artif. Intell., vol. 40, no. 12, 2026, pp. 9867--9875.
\bibitem{r27} N. Carion, F. Massa, G. Synnaeve, N. Usunier, A. Kirillov, and S. Zagoruyko, ``End-to-end object detection with transformers,'' in Proc. Eur. Conf. Comput. Vis. (ECCV), 2020, pp. 213--229.
\bibitem{r28} A. Zheng, Y. Zhang, X. Zhang, X. Qi, and J. Sun, ``Progressive end-to-end object detection in crowded scenes,'' in Proc. IEEE/CVF Conf. Comput. Vis. Pattern Recognit. (CVPR), 2022, pp. 847--856.
\bibitem{r29} A. Dosovitskiy, G. Ros, F. Codevilla, A. Lopez, and V. Koltun, ``CARLA: An open urban driving simulator,'' in Proc. Conf. Robot Learn. (CoRL), vol. 78, 2017, pp. 1--16.
\bibitem{r30} S. Shah, D. Dey, C. Lovett, and A. Kapoor, ``AirSim: High-fidelity visual and physical simulation for autonomous vehicles,'' in Field and Service Robotics (Springer Proceedings in Advanced Robotics). Cham, Switzerland: Springer, 2018, pp. 621--635.
\bibitem{r31} H. Caesar et al., ``nuScenes: A multimodal dataset for autonomous driving,'' in Proc. IEEE/CVF Conf. Comput. Vis. Pattern Recognit. (CVPR), 2020, pp. 11618--11628.
\bibitem{r32} T.-Y. Lin, P. Goyal, R. Girshick, K. He, and P. Dollár, ``Focal loss for dense object detection,'' in Proc. IEEE Int. Conf. Comput. Vis. (ICCV), 2017, pp. 2999--3007.
\bibitem{r33} F. Li, H. Zhang, S. Liu, J. Guo, L. M. Ni, and L. Zhang, ``DN-DETR: Accelerate DETR training by introducing query denoising,'' in Proc. IEEE/CVF Conf. Comput. Vis. Pattern Recognit. (CVPR), 2022, pp. 13609--13617.
\bibitem{r34} K. He, X. Zhang, S. Ren, and J. Sun, ``Deep residual learning for image recognition,'' in Proc. IEEE Conf. Comput. Vis. Pattern Recognit. (CVPR), 2016, pp. 770--778.
\bibitem{r35} J. Dai et al., ``Deformable convolutional networks,'' in Proc. IEEE Int. Conf. Comput. Vis. (ICCV), 2017, pp. 764--773.
\bibitem{r36} X. Zhu, H. Hu, S. Lin, and J. Dai, ``Deformable ConvNets v2: More deformable, better results,'' in Proc. IEEE/CVF Conf. Comput. Vis. Pattern Recognit. (CVPR), 2019, pp. 9300--9308.
\bibitem{r37} J. Deng, W. Dong, R. Socher, L.-J. Li, K. Li, and L. Fei-Fei, ``ImageNet: A large-scale hierarchical image database,'' in Proc. IEEE Conf. Comput. Vis. Pattern Recognit. (CVPR), 2009, pp. 248--255.
\bibitem{r38} I. Loshchilov and F. Hutter, ``Decoupled weight decay regularization,'' in Proc. Int. Conf. Learn. Represent. (ICLR), 2019. 
\bibitem{geosem4d} J. Zha, P. Su, J. Zhang, and C. Yuan, ``GeoSem4D: Enhancing spatiotemporal collaborative multi-agent perception via geometry-semantic evidence,'' 2026, arXiv:2612.08119.
\end{thebibliography}
\end{document}